%% file: BoCon.tex
\documentclass[letterpaper,journal]{IEEEtran}
\usepackage{cite}
\usepackage{amsmath,amssymb}
\usepackage{graphicx}
\usepackage{booktabs}
\usepackage{latexml}
\usepackage[hidelinks,pdfusetitle]{hyperref}

\title{BoCon: An Extremely Low-Cost Universal Robot Teleoperation Framework}
\input{authors}

\begin{document}
\maketitle
\iflatexml
\noindent
\textsuperscript{*}Equal contribution.\quad
\textsuperscript{\ensuremath{\dagger}}Corresponding author:
\href{mailto:maxg@mail.neu.edu.cn}{Xiaoguang Ma}.
\par
\fi

\begin{abstract}
Despite its success in embodied intelligence (EI), existing teleoperation frameworks are limited by strong platform-specific design and high cost, which severely hinder their application in EI research, especially for large-scale deployment. To address these issues, this paper proposes BoCon, an extremely low-cost universal robot teleoperation framework, wherein commercial gaming controllers are integrated with systematic robotic kinematic modeling to achieve high-precision control of multi-degree-of-freedom manipulators and an angle alignment-speed approximation control paradigm is proposed to address the limitations of traditional teleoperation in terms of data quality and control intuitiveness. The BoCon is compatible with nearly all manipulators and simulation platforms, and as far as we know, it achieves the lowest cost among all teleoperation frameworks. Comprehensive experiments across diverse physical robots and simulation demonstrate BoCon’s superior cost-effectiveness and ability to significantly reduce technical and economic barriers for robotic demonstration data collection. We open-source both the hardware design and software code of BoCon to foster EI research community (\url{https://github.com/box2ai-robotics/bocon}).
\end{abstract}


\section{Introduction}
Embodied intelligence (EI) aims to equip intelligent agents with the capability to actively perceive the surrounding environment, conduct efficient human-robot interactions (HRIs) \cite{9791395}, \cite{9903078}, \cite{10059173}, \cite{10183647}, and make autonomous decisions. In the past two to three years, the iteration speed of open-source algorithms for EI robots has accelerated significantly. These trends have enabled researchers in EI robotics, especially young students, to quickly enter the field and master SOTA algorithms.

\begin{figure*}
    \centering
    \includegraphics[width=0.8\linewidth,alt={A handheld controller connects to physical and simulated robots through state synchronization, inverse kinematics, and safety verification.}]{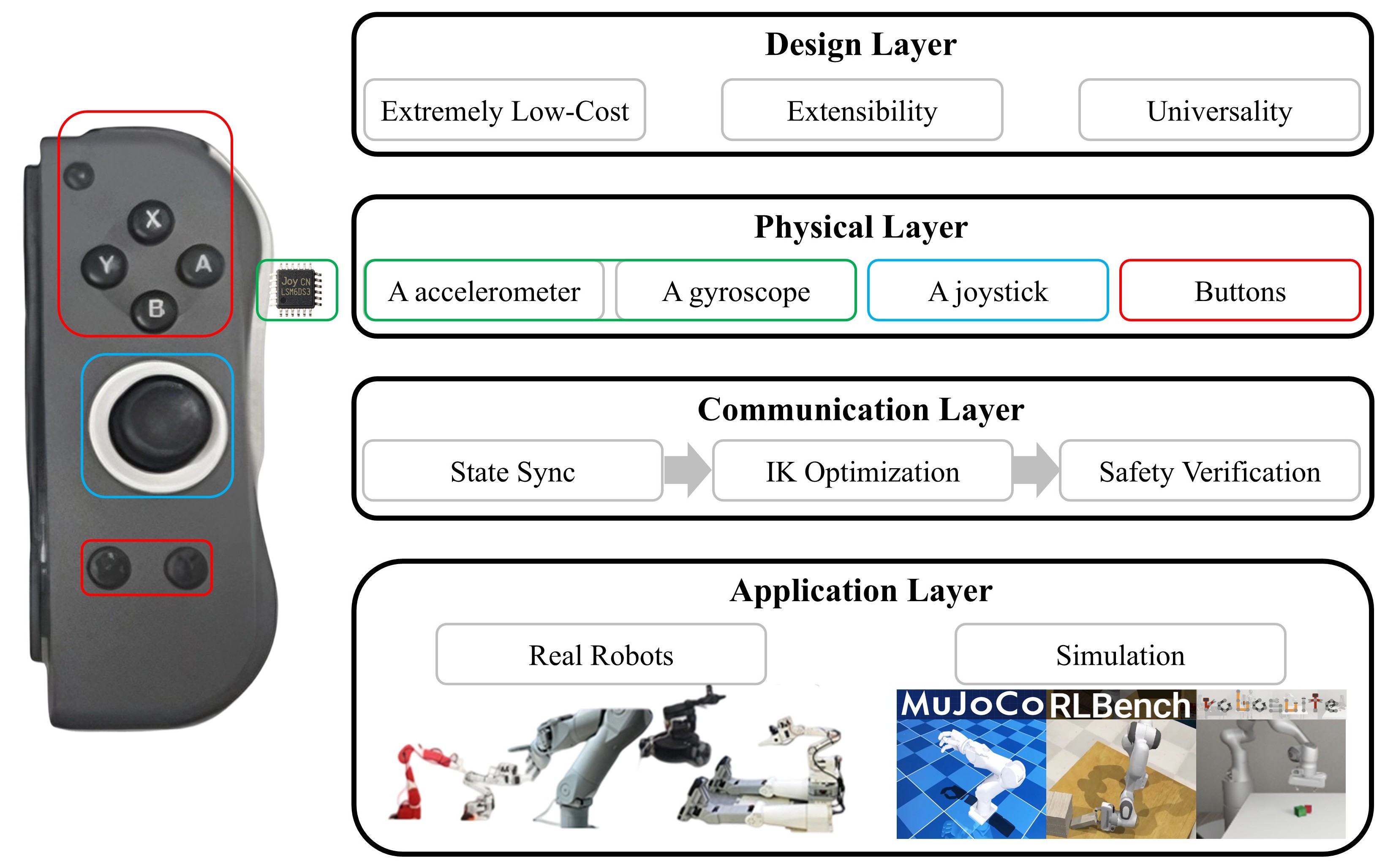}
    \caption{Overall framework of BoCon.}
    \label{fig:1}
\end{figure*}

Nevertheless, despite the substantial progress achieved in EI algorithms and HRIs, the practical deployment of teleoperation systems for EI still confronts critical bottlenecks that impede real-world applications.

Specifically, the state-of-the-art teleoperation for EI currently suffer from two critical limitations: prohibitive hardware costs and overly cumbersome equipment configurations. Conventional teleoperation-based schemes, such as leader-follower and exoskeleton-driven teleoperation, require multiple sets of robotic arm hardware and suffer from limited compatibility with different robotic platforms \cite{zhao2023learning}, \cite{dmrobot2025dmexton2}, \cite{elephant2026mycontroller}, \cite{dexrobot2024dexcap}. VR-based teleoperation systems, on the other hand, rely on high-end proprietary hardware, leading to substantial procurement and maintenance expenses that are prohibitive for most research groups and small enterprises \cite{meta2023quest3}, \cite{htc2024vivefocusvision}. Meanwhile, some wearable and mobile platforms integrate sets of sensor modules in pursuit of comprehensive data acquisition, resulting in bulky and heavy devices \cite{fu2024mobile}, \cite{manus2024metaglovespro}, \cite{wang2024dexcap}. This not only impairs the operational flexibility of human operators, compromising the naturalness and authenticity of the collected data, but also makes the devices unsuitable for complex scenarios such as confined workspaces and dynamic HRI tasks. In fact, the development of an ultra-low-cost, lightweight, and highly extensible teleoperation system for EI has become an urgent imperative for EI research and education.

This paper introduces BoCon, a highly scalable and universal teleoperation framework that redefines the cost-efficiency and universality benchmarks of robot teleoperation controllers, as shown in Fig. \ref{fig:1}. BoCon is engineered as a compact, portable, single-handed control device, with its core mechanism lying in the seamless integration of the controller's attitude sensors, joysticks, and push-buttons with the model-based kinematic calculations of robotic manipulators. The key contributions of this work are as follows:
\begin{itemize}
\item  The BoCon achieves the lowest cost among all currently available teleoperation frameworks, and the hardware components of the BoCon are meticulously selected and precisely calibrated, realizing high-precision robotic control while minimizing the accumulation of zero-drift errors.
\item The BoCon is compatible with nearly all manipulators on the market and simulation platforms, attributing to its optimal hardware and software design.
\item Angle alignment-speed approximation is proposed to enhance data collection optimization, and comprehensive comparison tests of model inference validate its effectiveness, elucidating its great potential as a standard teleoperation solution.
\end{itemize}

\section{Related Work}

\subsection{Robotic Teleoperation Systems}

Robotic teleoperation systems serve as a core bridge for human-robot interaction, with prevalent implementations including air mice \cite{3dconnexion2025spacemouse}, augmented reality (AR)-based devices \cite{gong2025augmented}, and virtual reality (VR)-based equipment \cite{ding2025bunny},  \cite{Wen2025DexterousTO}, among others \cite{Rakita2017AMR}, \cite{Chi2024UniversalMI}. Such teleoperation devices typically operate in an abstract end-effector space, limiting users’ ability to accurately perceive the kinematic structure and inherent constraints of the manipulator. Furthermore, inproper user operations that exceed the manipulator's singular configurations or restricted workspace may result in mechanical damage or loss of control, increasing the complexity of teleoperation. Additionally, the costs of these devices remain prohibitively high for most researchers.

ALOHA-style leader-follower teleoperation systems \cite{zhao2023learning}, \cite{fu2024mobile}, \cite{Yan2025ACEFAC}, \cite{jiang2025brs} represent another widely adopted category of teleoperation hardware. The fully isomorphic mechanical design of the ALOHA systems enables ultra-fine-grained operational control, aligning the follower arm's motions more closely with human intent and significantly boosting task success rates. Nevertheless, these systems suffer from a critical limitation of poor universality: while they achieve high compatibility with specific manipulator structures, they usually cannot control other commercially available manipulators. Moreover, as dedicated data collection devices, they lack functional buttons tailored for efficient demonstration data acquisition.

\subsection{Low-cost Dataset Collection Methods}

Learning from demonstration has emerged as a dominant framework for enabling robotic manipulation tasks in EI. State-of-the-art approaches, including imitation learning \cite{hussein2017imitation}, \cite{chi2025diffusion} and vision-language-action (VLA) models \cite{black2024pi_0}, \cite{kim2024openvla}, \cite{Brohan2023RT2VM}, are heavily reliant on high-quality and large-scale datasets for effective training. Compiling the tens of thousands of demonstration samples required for VLA model training within a reasonable timeframe either necessitates substantial investment in high-end data collection hardware or entails extreme time cost, as exemplified by the 17-month data collection campaign reported by \cite{Brohan2022RT1RT}. To mitigate this critical barrier, extensive efforts have been devoted to developing low-cost data collection solutions and enhancing their compatibility across multiple robotic platforms, For example, GELLO \cite{Wu2023GELLOAG} and U-ARM \cite{Zou2025UARMU} adopt the same design philosophy as ALOHA, using a simplified, universal mechanical structure as the leader arm to strike a balance between teleoperation accuracy and hardware cost. 

\begin{table}
\caption{Comparison of Typical Robot Teleoperation Solutions\label{tab:cost}}
\begin{center}
\setlength{\tabcolsep}{3pt}
\begin{tabular}{ccc}
\toprule
 & \textbf{Device} & \textbf{Price(USD)} \\
 \midrule
VR/MR & Meta Quest 3 \cite{meta2023quest3} & \$500 \\
 & Vive Focus Vision \cite{htc2024vivefocusvision} & \$1,200 \\
 \midrule
Exoskeleton & DM-EXton2 \cite{dmrobot2025dmexton2} & \$3,000 \\
 & Elephant Robotics myController S570 \cite{elephant2026mycontroller} & \$1,300 \\
 \midrule
Wearable gloves & Manus Metagloves Pro \cite{manus2024metaglovespro} & \$4,850 \\
\midrule
Space mouse & SpaceMouse Enterprise Kit 2 \cite{3dconnexion2025spacemouse} & \$500 \\
\midrule
Leader-follower & ALOHA \cite{zhao2023learning} & \$24,000 \\
 & GELLO \cite{Wu2023GELLOAG} & \$300 \\
 & U-ARM \cite{Zou2025UARMU} & \$50 \\
 \midrule
Other controllers & Switch Pro & \$50 \\
 & Xbox & \$60 \\
\midrule
\textbf{Ours} & \textbf{BoCon} & \textbf{\$20} \\
\bottomrule
\end{tabular}
\end{center}
\end{table}

\begin{figure*}
    \centering
    \includegraphics[width=0.85\linewidth,alt={Time-lapse images show teleoperation of SO101 and Mark arms, a Lekiwi mobile robot, a dexterous hand, a bipedal robot, and an industrial welding robot.}]{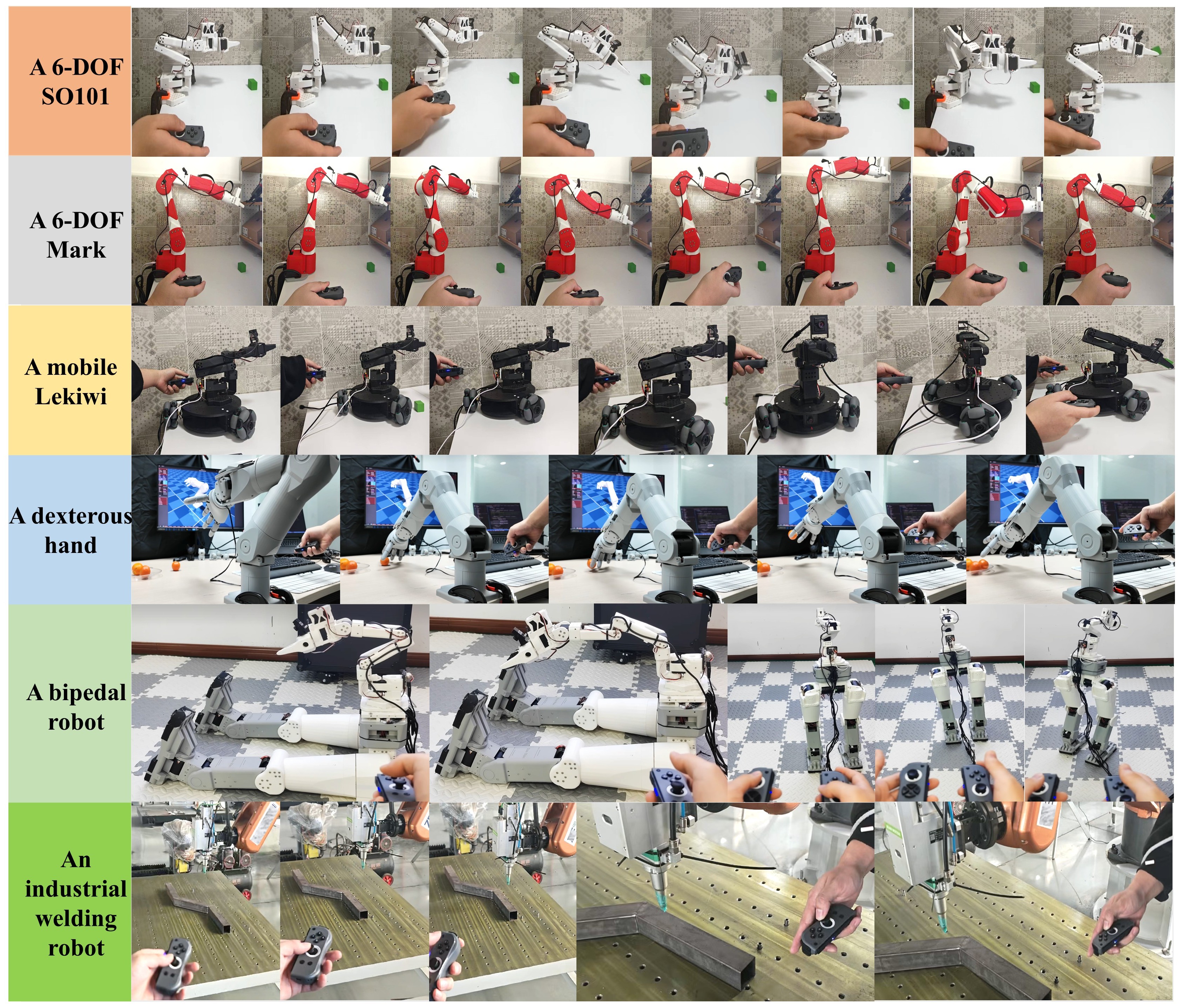}
    \caption{Six distinct robotic platforms integrated with the BoCon teleoperation system.}
    \label{fig:2}
\end{figure*}

\section{Teleoperation Device Design}

\subsection{BoCon Design Principles}
The design of BoCon is motivated by the need to develop an ultra-low-cost, universal, and highly scalable robotic teleoperation framework that can generate reliable demonstration data for model training. Its main design principles include:

\begin{itemize}
\item \textbf{Extremely low-cost}: From its inception, BoCon is intended to serve as a cost-efficient alternative to mainstream teleoperation devices, including VR systems, leader-follower manipulators, and exoskeletons. It provides a fully functional and user-friendly teleoperation system while achieving a drastic cost reduction to meet the large-scale dataset collection demands of researchers. BoCon's hardware cost is several times lower than that of GELLO and U-ARM, as shown in Table \ref{tab:cost}, and this cost advantage becomes more prominent in scenarios where large numbers of teleoperation devices are required.
\item \textbf{Extensibility}: The single-handed controller architecture of BoCon offers dual advantages: bilateral holding enables coordinated control of multiple manipulators, and the abundant physical buttons support the customization and implementation of extended functions. For instance, core data collection and robotic control operations such as joint homing, demonstration replay, data collection termination, next demonstration acquisition, and previous demonstration re-collection can all be triggered via dedicated buttons. In mobile robot teleoperation, buttons can also be mapped to typical motion commands, including forward movement and steering. In essence, the BoCon framework features exceptional extensibility: any function implementable through logical coding can be integrated into the controller via button mapping, empowering users to develop custom functions for specific application scenarios.
\item \textbf{Universality}: BoCon is compatible with the teleoperation of nearly all multi-degree-of-freedom manipulators, including 5-DOF and 6-DOF gripper manipulators (SO101, Mark), a dexterous hand manipulator (BOX-ARM), a mobile robot (Lekiwi), a bipedal robot, and an industrial welding robot, as illustrated in Fig. \ref{fig:2}. Beyond physical robotic platforms, BoCon achieves compatibility with most mainstream simulation benchmarks for synthetic dataset collection, including RLBench (CoppeliaSim), RoboSuite, and MuJoCo. This cross-platform compatibility provides researchers with flexible options for collecting both physical and simulated demonstration data.
\end{itemize}

\subsection{Key Steps for BoCon Instantiation\label{subsec:instantiation}}

The instantiation of the BoCon framework for a specific robotic platform includes following key steps: 

\textit{a) Manipulator kinematic modeling}: Establishing a robotic kinematic model is a prerequisite for accurately calculating joint angle variations during BoCon-based teleoperation. We adopt the elementary transform sequence (ETS) \cite{Haviland2020ASA} to construct the kinematic model. This method enables the derivation of a complete transform sequence via a straightforward traversal process, where the sequence encapsulates all elementary translational and rotational transformations from the robot base to the end-effector. The ETS-based modeling approach effectively reduces the technical complexity of adapting BoCon to different manipulators and further enhances the framework's universality.

\begin{figure}
    \centering
    \includegraphics[width=1\linewidth,alt={A side-view drawing of the SO101 arm marks the joint axes and link dimensions from base to gripper.}]{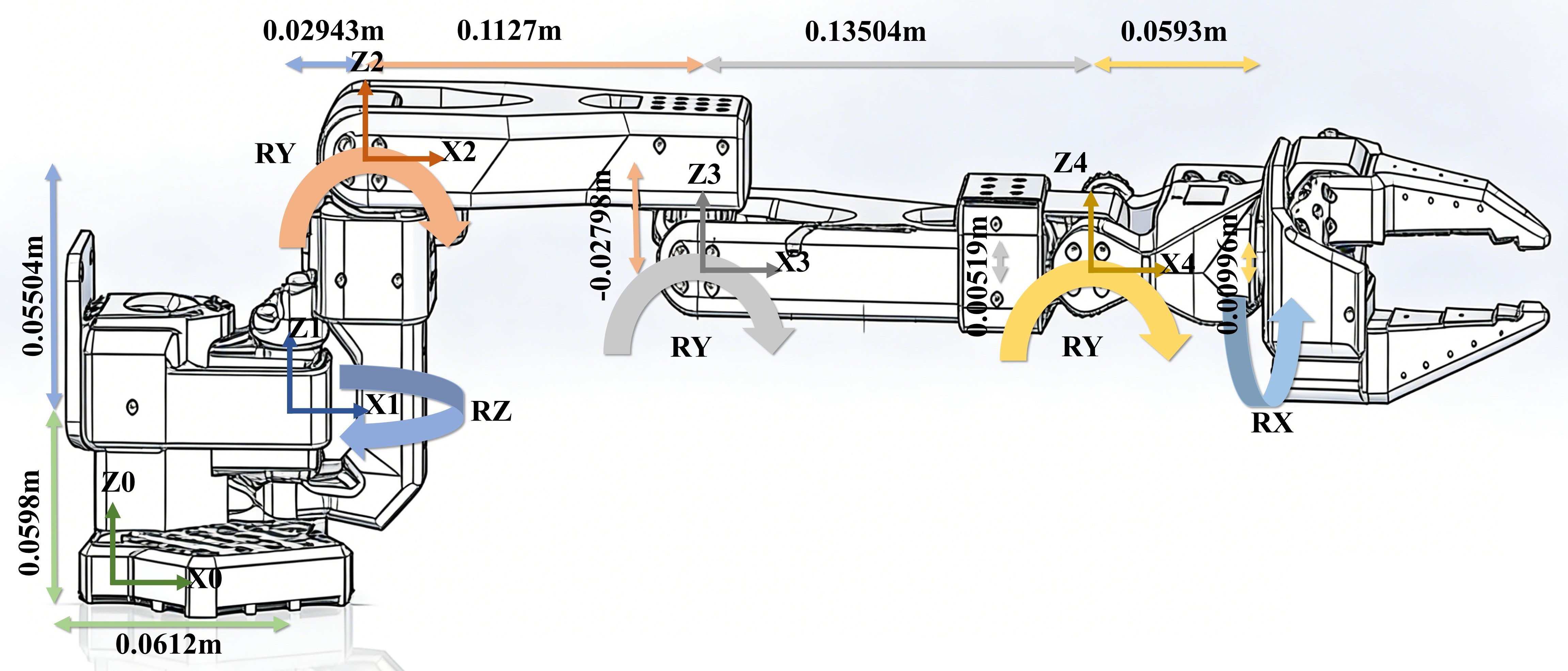}
    \caption{A diagram of the links and axes of the 5-DOF SO101 manipulator.}
    \label{fig:3}
\end{figure}

To illustrate the BoCon adaptation process, the original 5-DOF SO101 manipulator is selected as a case study. The kinematic model of this manipulator is formulated based on precise measurements of the link lengths between adjacent joints and the axis orientations relative to the global coordinate system in the predefined zero configuration, as depicted in Fig. \ref{fig:3}.

\textit{b) Motion verification integration}: Prior to the actual teleoperation with the BoCon controller, it is essential to verify the accuracy of the kinematic model, the precision of forward and inverse kinematics algorithms, and the calibration precision of joint space and Cartesian space limits.

Forward kinematics typically enables the calculation of the end-effector's spatial pose from a given set of joint angles. However, inverse kinematics computations may yield multiple sets of joint angle solutions under certain conditions. This can induce uncontrolled jitter in the manipulator, and is particularly prevalent in the operation of redundant-degree-of-freedom manipulators. To eliminate such problems in practical applications, the solution space of inverse kinematics is constrained to a finite set of feasible solutions by fixing specific joint parameters or introducing physical kinematic constraints. This so-called pseudo multi-solution phenomenon necessitates the careful selection of optimal joint configurations in trajectory planning and obstacle avoidance tasks. In the BoCon adaptation process, we first implement keyboard-based control of the end-effector's Cartesian position to observe the output of the inverse kinematics solver, then adjust the joint limit parameters and fine-tune the initial configuration of the manipulator to eliminate coaxial multi-solution issues.

\begin{figure}
    \centering
    \includegraphics[width=1\linewidth,alt={Keyboard and BoCon debugging share a loop for state synchronization, inverse kinematics optimization, and MuJoCo safety verification.}]{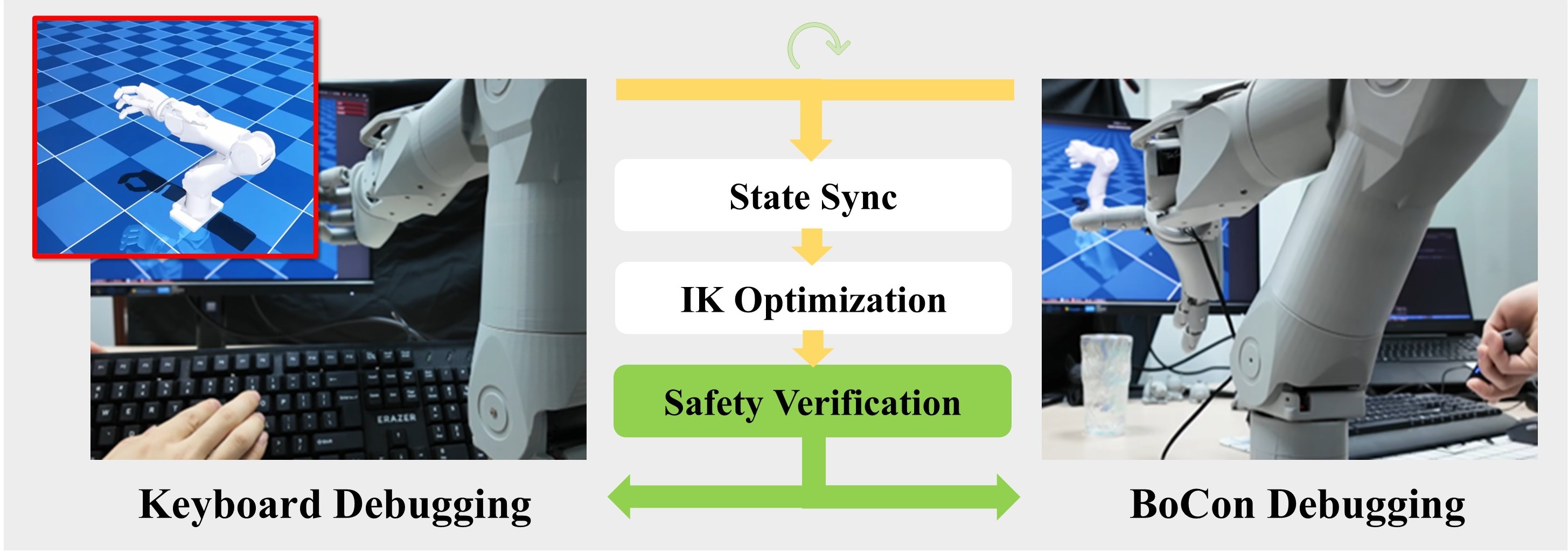}
    \caption{Motion verification integration and MuJoCo safety validation.}
    \label{fig:4}
\end{figure}

To ensure the kinematic feasibility and smooth execution of the manipulator's trajectory, the MuJoCo \cite{Todorov2012MuJoCoAP} engine is integrated as a digital twin for real-time motion verification, as depicted in Fig. \ref{fig:4}. The MuJoCo model fulfills three critical functions within the BoCon control pipeline:

First, it maintains a real-time synchronized state representation of the robot's configuration. The simulation model is initialized via the robot's MJCF description file, which loads joint definitions, kinematic chains, and geometric constraints. In each control cycle, the current joint configuration $q_t$ is stored in the $q_{pos}$ list, providing a consistent and reliable state baseline for subsequent computations.

Second, the real-time state of the MuJoCo simulation serves as the initial guess for inverse kinematics solving. When the BoCon controller outputs the target end-effector pose $p_{\text{target}} = [x, y, z, \phi, \psi, \gamma]^\top$, the current joint angles $q_{sim}$ of the simulation model are extracted and fed into the IK solver, $i.e.$,
\begin{equation}
q_{\text{IK}} = \text{IK}(q_{sim}, p_{\text{target}}).
\end{equation}
This approach leverages the temporal coherence of the robot's motion and significantly improves the convergence speed of the inverse kinematics solver and the continuity of its solutions compared with random initialization strategies.

Third, after a successful inverse kinematics solution, the results are verified through forward dynamic simulation in MuJoCo, where joint limit violations, self-collisions, and kinematic singularities are detected. If the verification fails, the controller reverts to the last valid joint configuration and resets the reference position of the BoCon controller, thereby preventing discontinuous or unsafe robotic motions. This closed-loop verification mechanism ensures that only physically realizable control commands are transmitted to the physical manipulator hardware, substantially enhancing the safety and reliability of the teleoperation system.

\textit{c) BoCon end-pose algorithms}: Real-time acquisition of the BoCon controller's button states, joystick position information, and gyroscope orientation data is achieved via Bluetooth wireless communication, serving as the fundamental input for calculating the pose increments of the manipulator's end-effector. Two distinct algorithms for computing end-effector pose increments are designed based on the controller's multimodal sensing data, enabling flexible and precise teleoperation.

\textbf{Planar movement increment calculation:}
The first algorithm computes the translational increments of the end-effector from the joystick displacement. Given the two-axis joystick readings $j_x, j_y \in [-1, 1]$, two binary Z-axis offset buttons $b_{\text{up}}, b_{\text{down}} \in \{0, 1\}$, and a configurable motion scale factor $k \in \mathbb{R}^{+}$, the joystick deflection is first converted into polar coordinates to obtain the radial magnitude $r$ and the angular direction $\theta$, $i.e.$,
\begin{align}\label{eq:polar}
  &r = \sqrt{j_x^{2} + j_y^{2}}, \\
  &\theta = \text{atan2}(j_y,\; j_x), 
\end{align}
where $r \in [0, \sqrt{2}\,]$ quantifies the displacement magnitude and $\theta \in (-\pi, \pi]$ represents the deflection direction. The position increments of the end-effector in the horizontal plane are then obtained by projecting the scaled radial magnitude along the joystick direction as
\begin{subequations}\label{eq:xy_inc}
\begin{align}
  &\Delta x = k \, r \cos\theta, \label{eq:xy_incA}\\
  &\Delta y = k \ r \sin\theta. \label{eq:xy_incB}
\end{align}
\end{subequations}
The vertical increment is determined by the differential state of two dedicated push-buttons, formulated as
\begin{equation}\label{eq:z_inc}
  \Delta z = k \, (b_{\text{up}} - b_{\text{down}}).
\end{equation}
The complete three-axis position increment vector is assembled as $\Delta p = [\Delta x,\; \Delta y,\; \Delta z]^\top \in \mathbb{R}^{3}$ and returned for downstream inverse kinematics computation. Beyond independent control of the X and Y axes, the joystick can also drive the end-effector to generate displacement increments along arbitrary joystick orientations, enabling continuous planar motion control.

\begin{figure}
    \centering
    \includegraphics[width=1\linewidth,alt={Gyroscope and accelerometer data pass through complementary and low-pass filters. The filtered orientation and joystick position increments form an end-effector pose command.}]{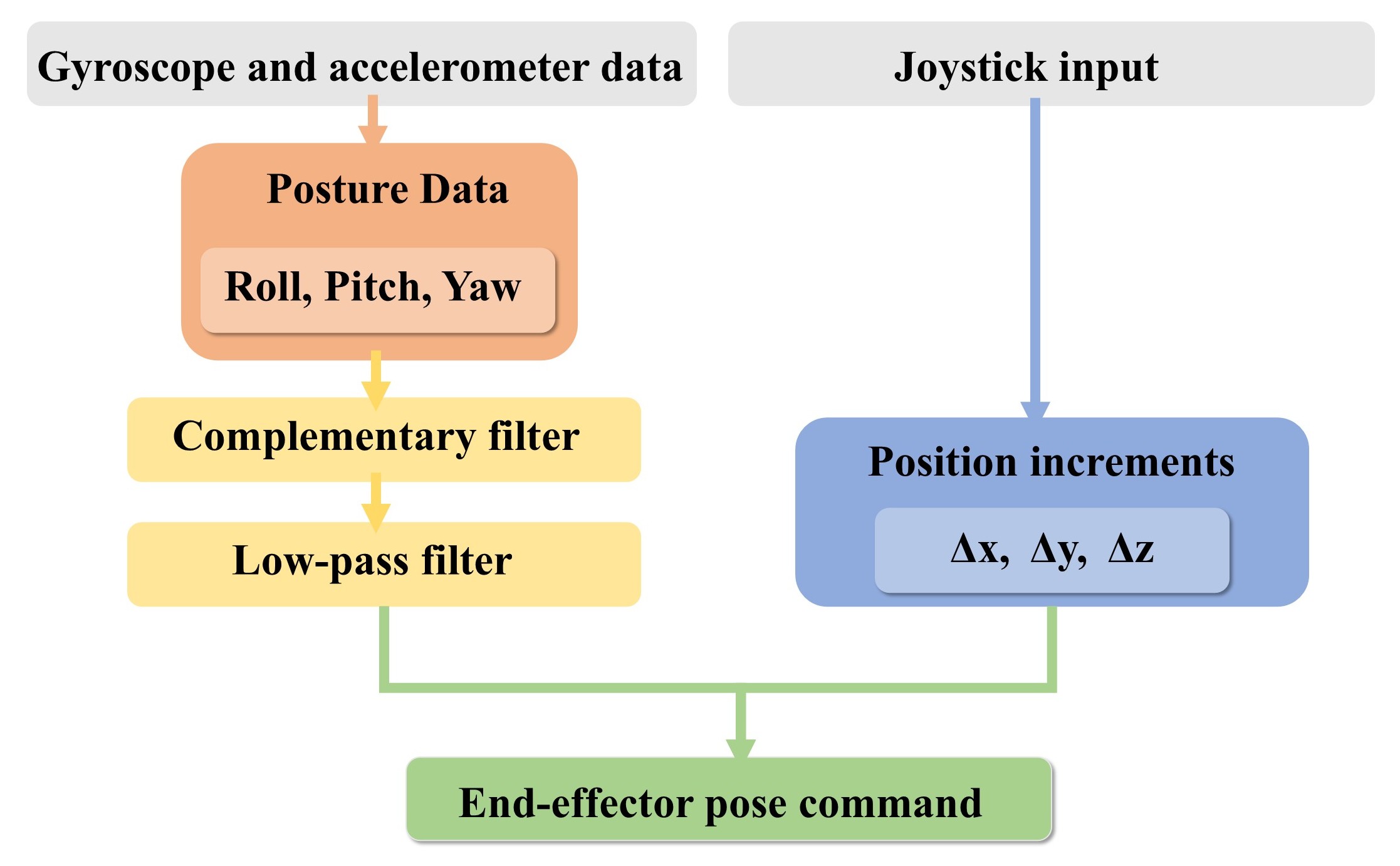}
    \caption{Leading control flowchart.}
    \label{fig:5}
\end{figure}

\textbf{Leading control:}
The second algorithm implements the leading control mode, in which the 6-DOF pose increments of the end-effector are estimated by fusing the triaxial accelerometer readings $a = (a_x, a_y, a_z)^\top \in \mathbb{R}^{3}$, the triaxial gyroscope angular velocities $\omega = (\omega_x, \omega_y, \omega_z)^\top \in \mathbb{R}^{3}$, and the joystick inputs $j = (j_x, j_y, j_z)^\top$, given the current end-effector pose $p_t \in \mathbb{R}^{6}$. Three parameters govern this process: a complementary filter coefficient $\alpha \in (0, 1)$, a sampling time interval $\Delta t \in \mathbb{R}^{+}$, and a scale factor $k \in \mathbb{R}^{+}$. The target output is the set of joint angles $\theta = [\theta_1, \theta_2, \ldots, \theta_n]^\top \in \mathbb{R}^{n}$, as shown in Fig. \ref{fig:5}.

The procedure comprises three stages: attitude estimation, pose increment computation, and inverse kinematics solving. In the attitude estimation stage, the accelerometer provides reference angles under quasi-static conditions, $i.e.$,
\begin{subequations}\label{eq:acc_angles}
\begin{align}
  &\psi_{acc} = \text{atan2}\!\bigl(a_x,\; \sqrt{a_y^{2} + a_z^{2}}\,\bigr), \label{eq:acc_anglesA}\\
  &\phi_{acc} = \text{atan2}(a_y,\; {-a_z}), \label{eq:acc_anglesB}
\end{align}
\end{subequations}
where $\psi_{acc}$ and $\phi_{acc}$ denote the pitch and roll angles derived from the gravitational projection of $a$, respectively. For a given time interval $\Delta t$, the gyroscope yields angular increments $\Delta\phi_x = \omega_x \Delta t$ and $\Delta\phi_y = \omega_y \Delta t$ by integrating the angular velocity data. To suppress short-term gyroscope noise and long-term accelerometer drift, a complementary filter~[32] fuses the two modalities through weighted combination, and a configurable low-pass filter $\text{LPF}[\cdot]$ is subsequently applied, yielding
\begin{subequations}\label{eq:comp_filter}
\begin{align}
  &\psi_t = \text{LPF}\!\bigl[\,\alpha\,(\psi_{t-1} + \Delta\phi_y) + (1 - \alpha)\,\psi_{acc}\,\bigr], \label{eq:comp_filterA}\\
  &\phi_{t} = \text{LPF}\!\bigl[\,\alpha\,(\phi_{t-1} + \Delta\phi_x) + (1 - \alpha)\,\phi_{acc}\,\bigr], \label{eq:comp_filterB}
\end{align}
\end{subequations}
where $\psi_{t-1}$ and $\phi_{t-1}$ are the pitch and roll estimates from the previous time step, respectively. The coefficient $\alpha$ balances the gyroscope-integrated predictions against the accelerometer references: a larger $\alpha$ favors the gyroscope response, whereas a smaller $\alpha$ emphasizes static gravitational alignment. The $\text{LPF}[\cdot]$ eliminates residual high-frequency jitter in the fused output.

In the pose increment computation stage, a forward direction vector $d \in \mathbb{R}^{3}$ is constructed from the current yaw angle $\gamma$ and pitch angle $\psi_t$ to align the translational motion with the controller's body-frame orientation, $i.e.$,
\begin{equation}\label{eq:direction}
  d = \bigl[\cos\gamma\cos\psi_t,\;\;
               \sin\gamma\cos\psi_t,\;\;
               \sin\psi_t\bigr]^\top.
\end{equation}
The translational increments of the end-effector are then computed by scaling the joystick input along $d$, and the 6-DOF target pose is formed by augmenting the current pose $p_t$ with both translational and rotational components, $i.e.$,
\begin{align}\label{eq:pos_inc}
  &\Delta p_{trans} = k \, \text{diag}(j) \, d, \\
  &p_{\text{target}} = p_t + [\Delta p_{trans}^\top,\;\,
  \phi_t,\; \psi_t,\; \gamma]^\top \in \mathbb{R}^{6},
\end{align}
where $\text{diag}(j)$ denotes the diagonal matrix formed by the joystick inputs, ensuring independent scaling of each translational axis along $d$, and $p_{\text{target}}$ encapsulates the complete target pose comprising position $(x, y, z)$ and orientation $(\phi, \psi, \gamma)$.

In the inverse kinematics solving stage, the system invokes the IK solver to map the target end-effector pose to the joint space, $i.e.$,
\begin{equation}\label{eq:ik}
  \theta = [\theta_1, \theta_2, \ldots, \theta_n]^\top = \text{IK}(q_{\text{current}},\; p_{\text{target}}),
\end{equation}
where $q_{\text{current}} \in \mathbb{R}^{n}$ represents the current joint configuration used as the initial guess to ensure solution continuity. For each joint $i \in \{1, 2, \ldots, n\}$, the resolved angle $\theta_i$ is transmitted to the corresponding motor driver via the manipulator's main control system. Upon receiving the control signals, the drivers execute the designated actions, enabling the end-effector to reach $p_{\text{target}}$ accurately and complete the predefined robotic task.

Additional physical buttons on the BoCon controller are configured with extended functions to facilitate efficient data collection, such as demonstration recording termination and re-recording. For specialized robotic platforms (e.g., manipulators with dexterous hands, mobile robotic chassis, or bipedal robots), preset motion gestures can be triggered via dedicated buttons, and the joysticks or buttons of the left and right BoCon controllers can be assigned to control the locomotion of the mobile platforms, enabling integrated teleoperation of motion and manipulation. This design embodies the high extensibility and universality that distinguish BoCon from other teleoperation devices.

It is worth noting that the raw IMU data from any consumer-grade controller inevitably suffer from sensor noise, zero-drift accumulation, and limited sampling precision, making them unsuitable for direct use in robot teleoperation. The BoCon software incorporates a dedicated correction pipeline tailored to the Joy-Con's sensor characteristics. Upon initialization, an automatic two-second gyroscope calibration establishes a zero-drift baseline. During operation, a complementary filter fuses accelerometer and gyroscope data to suppress short-term noise and long-term drift, followed by a configurable low-pass filter for output smoothing, as shown in Fig. \ref{fig:5}. Additionally, a one-button yaw reset mechanism corrects accumulated drift during prolonged sessions. These corrections transform the Joy-Con's raw sensor output into stable and reliable pose increments for teleoperation.

\subsection{BoCon Compatibility and Adaptability Analysis}

This subsection provides a systematic comparison of mainstream commercial controllers from both quantitative hardware specifications and ergonomic perspectives, as shown in Table \ref{tab:hardware}, to determine which controller to use for the BoCon design.

The BoCon teleoperation framework imposes three critical requirements on controller hardware: (1) a built-in six-axis inertial measurement unit (IMU) comprising a three-axis accelerometer and a three-axis gyroscope, which serves as the hardware foundation for the leading control mode described in subsection \ref{subsec:instantiation} (c); (2) a native single-handed grip design that enables the operator to comfortably hold the device with one hand while simultaneously accessing all necessary buttons; and (3) a separable or inherently independent form factor that allows the operator to hold one controller in each hand, enabling coordinated control of dual-arm manipulators without purchasing two complete gamepad sets. Table \ref{tab:hardware} presents a comprehensive comparison of six representative controllers across the aforementioned dimensions and other relevant metrics.

\begin{table*}
\caption{A Comprehensive Hardware Comparison of Mainstream Commercial Controllers on the Market\label{tab:hardware}}
\begin{center}
\begin{tabular}{ccccccc}
\toprule
Characteristic & \textbf{Joy-Con (BoCon)} & PS5 DualSense & Xbox & 8BitDo Ultimate & Switch Pro & Standard BT \\
\midrule
Six-axis IMU & \checkmark & \checkmark & $\times$ & \checkmark (BT) & \checkmark & $\times$ \\
Native one-handed design & \checkmark & $\times$ & $\times$ & $\times$ & $\times$ & $\times$ \\
Separable dual-arm control & \checkmark & $\times$ & $\times$ & $\times$ & $\times$ & $\times$ \\
Unit weight & 49g & 280g & 280g & 228g & 246g & N/A \\
Buttons (one hand) & 8+ & 6 & 6 & 6 & 6 & 4--8 \\
BT communication delay & 15ms & 10ms & 8ms & 12ms & 15ms & 20--50ms \\
IMU sampling rate & 60Hz & 200Hz & N/A & N/A & 60Hz & N/A \\
Unit price & \$20 & \$70 & \$60 & \$15--30 & \$50 & \$50 \\
Open source driver & Mature & Partial & Mature & Partial & Mature & Partial \\
Suitability rating & $\bigstar\bigstar\bigstar\bigstar\bigstar$ & $\bigstar\bigstar\bigstar$ & $\bigstar\bigstar$ & $\bigstar\bigstar\bigstar$ & $\bigstar\bigstar$ & $\bigstar$ \\
\bottomrule
\end{tabular}
\end{center}
\end{table*}

\begin{figure}
    \centering
    \includegraphics[width=1\linewidth,alt={Labels identify the Joy-Con controls for motion, gripper operation, homing, and episode recording. Arrows show the mapping of roll, pitch, and yaw to the robot.}]{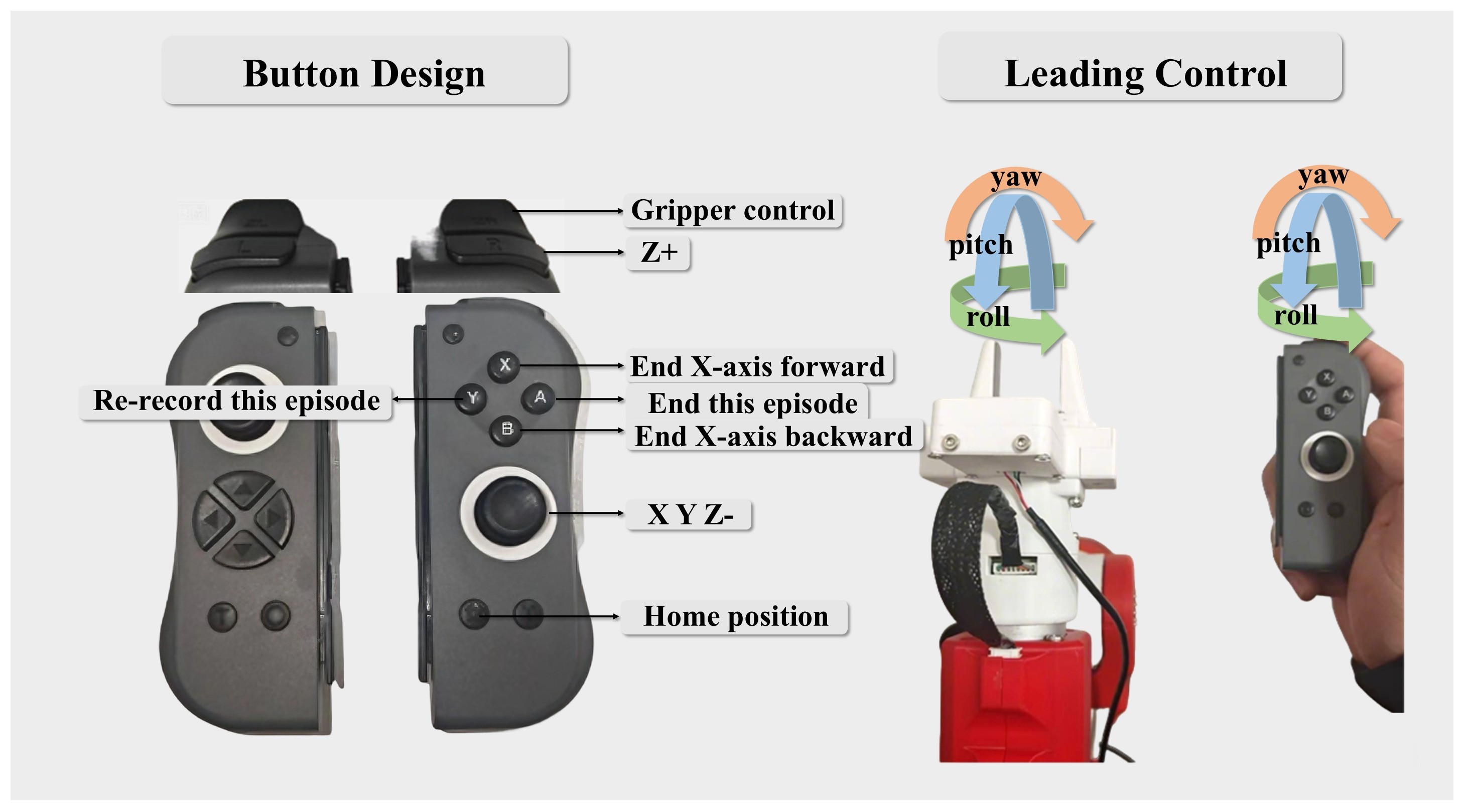}
    \caption{BoCon button function definition.}
    \label{fig:6}
\end{figure}

In fact, the Joy-Con is the only device that simultaneously offers a built-in six-axis IMU, native single-handed design, and separable dual-arm control capability, all at an extremely low price. Although the PS5 DualSense, Switch Pro, and 8BitDo Ultimate Bluetooth edition are also equipped with IMUs, they are all designed as two-handed gamepads, lacking single-handed grip and detachable form factors. These unique features make the Joy-Con the optimal hardware platform for the BoCon teleoperation framework, as shown in Fig. \ref{fig:6}.

Crucially, this pipeline cannot be trivially transferred to other commercial controllers. Controllers such as the Xbox Wireless lack an IMU entirely, making leading control fundamentally impossible. Although the PS5 DualSense and 8BitDo Ultimate do incorporate IMUs, their proprietary communication protocols and limited open-source driver support prevent direct access to raw IMU data with the granularity required for real-time pose estimation and calibration. In contrast, the Joy-Con benefits from a mature, well-documented, and open-source HID driver ecosystem that exposes raw three-axis accelerometer and gyroscope readings at 60 Hz, providing the necessary data foundation for the entire correction pipeline. The combination of accessible raw sensor data and proven software support makes the Joy-Con the most software-compatible controller for the BoCon framework.

\subsection{Angle Alignment-Speed Approximation (AASA)}

AASA framework is the conceptual core of BoCon data collection. It structures teleoperation by decomposing manipulation into two sequential phases—first aligning the end-effector orientation, then modulating approach speed—thereby embedding principled motion priors into demonstration data.

The AASA mirrors the well-established two-phase model of human aimed movements \cite{woodworth1899accuracy}: an initial ballistic phase rapidly brings the limb near the target, followed by a feedback-driven corrective phase. In BoCon, angle alignment corresponds to the ballistic orienting, while Speed Approximation embodies the corrective adjustment. This "coarse-to-fine" sequence not only mimics natural human efficiency but also directly addresses Fitts' speed-accuracy trade-off \cite{fitts1954information}. By first ensuring proper orientation—effectively reducing the effective target width in the angular dimension—the operator lowers the index of difficulty for subsequent translation.

Furthermore, the concept of morphological computation \cite{wakatsuki2026entropy} suggests that the body's mechanical properties can stabilize movements under uncertainty. By guiding operators to follow a structured pattern, the AASA implicitly captures these embodied strategies, embedding not only kinematic trajectories but also physical priors that enhance policy generalization.

In summary, AASA transforms an intuitive heuristic into a theoretically grounded data collection paradigm. By leveraging both classical motor control principles and modern insights from information theory, the BoCon can directly generate natural, fluid, machine-learning-friendly, and scalable demonstration data.

\section{Experiments}

\subsection{User Study Procedure}

\begin{figure*}
    \centering
    \includegraphics[width=0.85\linewidth,alt={Five columns of sequential photographs show static grasping, dynamic grasping, stacking three cubes, inserting a pen, and grasping around obstacles.}]{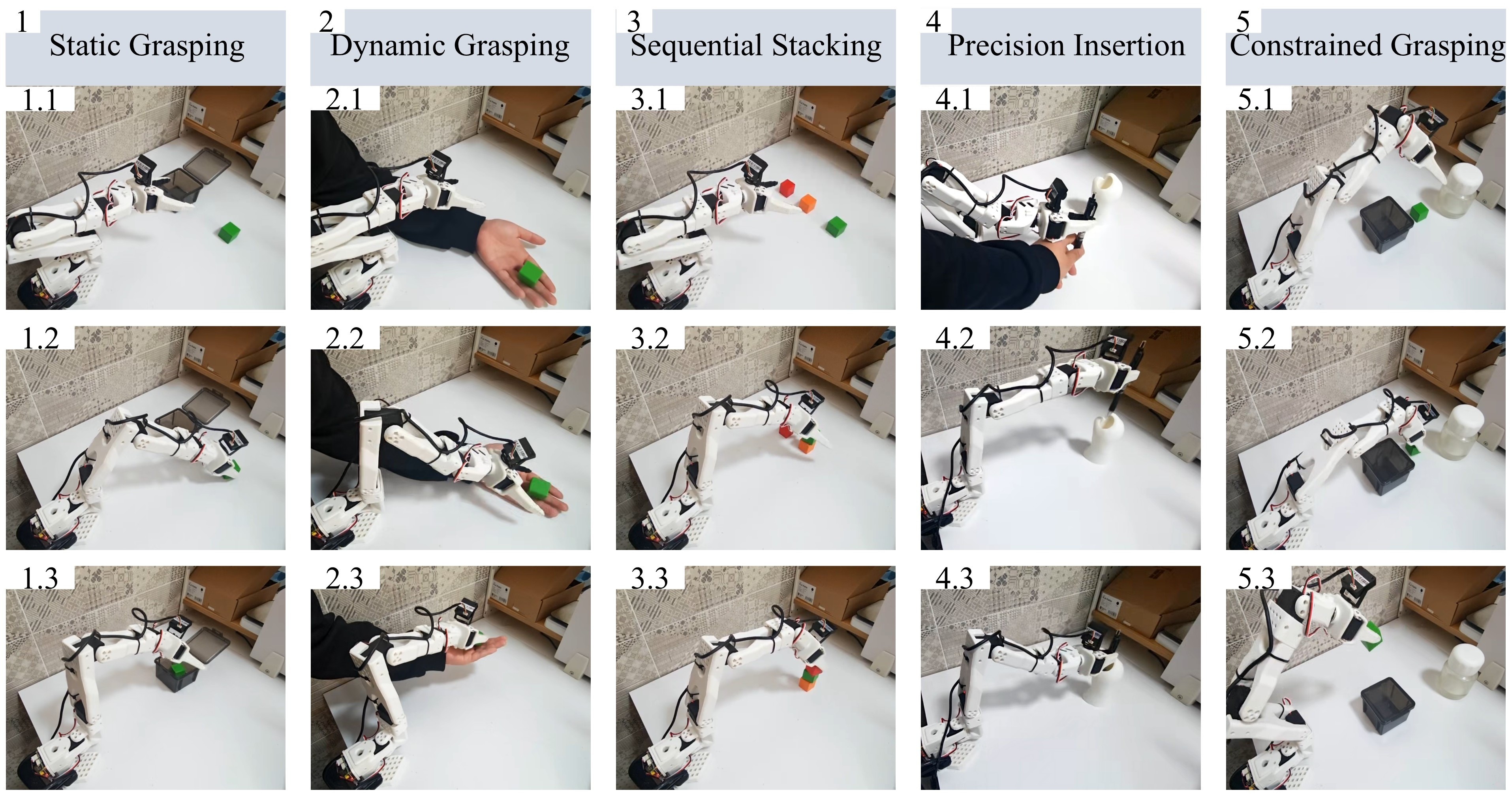}
    \caption{\textbf{Task 1 Static Grasping:} The manipulator grasps a 3 cm cube from a fixed position (1.2) and places it into a storage box 10 cm away (1.3). \textbf{Task 2 Dynamic Grasping:} The manipulator tracks a 3 cm cube moving in a person's hand at matched speed for 3 s (2.2) and then grasps the moving object stably (2.3). \textbf{Task 3 Sequential Stacking:} The manipulator grasps three 3 cm cubes sequentially and stacks them into a centered 3-layer tower that remains stable for more than 5 s (3.2, 3.3). \textbf{Task 4 Precision Insertion:} The manipulator grasps a $\Phi$0.8 cm ballpoint pen (4.2) and inserts it into a $\Phi$2.5 cm pen holder (4.3). \textbf{Task 5 Constrained Grasping:} Two obstacles are placed in line with the target at 5 cm intervals (5.2), and the manipulator plans a collision-free trajectory to grasp a 3 cm cube (5.3).}
    \label{fig:7}
\end{figure*}

To objectively evaluate BoCon's performance in real-world scenarios, we carefully design five manipulation tasks, as shown in Fig. \ref{fig:7}. All tasks are executed on the 5-DOF SO101 manipulator, which has a workspace radius of 50 cm and an effective payload of 500 g, representing a typical desktop collaborative manipulator, as shown in Fig. \ref{fig:3}. We conduct direct comparative experiments between BoCon teleoperation and a leader-follower teleoperation system (ALOHA-style, using another SO101 as the leader arm).

Twelve participants are recruited, each receiving one hour of training prior to the formal experiment. To differentiate dataset quality, participants are divided into two groups. Six  participants are specifically instructed on the AASA principle: align the manipulator end with the target at task initiation, approach via the shortest path and speed within the camera range, decelerate near the target, and fine-tune the end-effector pose to achieve precise operation. The other six  participants have no additional requirements and collect data freely.
 
Each participant completes all five tasks using both teleoperation methods, with ten repetitions per task. Task order is randomized to eliminate learning effects, and a 15-minute rest period is set between the two operation methods. We record task success, failure mode or task completion time as applicable.

\subsection{User Study Results}

In Table \ref{tab:comparison}, BoCon achieves an average success rate of 84\%, with only a 5\% gap compared to the leader-follower arm system. This result indicates that despite employing a completely different control paradigm, the BoCon can still approach the performance of leader-follower arm systems in most operation tasks.

\begin{table}
\caption{Success Rate Comparison\label{tab:comparison}}
\begin{center}
\begin{tabular}{ccc}
\toprule
Task & \textbf{BoCon} & Leader-Follower \\
\midrule
Static Grasping & 1.00 & 1.00 \\
Dynamic Grasping & 0.96 & 0.94 \\
Sequential Stacking & 0.64 & 0.72 \\
Precision Insertion & 0.90 & 0.97 \\
Constrained Grasping & 0.70 & 0.80 \\
\midrule
Average & 0.84 & 0.89 \\
\bottomrule
\end{tabular}
\end{center}
\end{table}

\begin{figure*}
    \centering
    \includegraphics[width=0.7\linewidth,alt={Mean completion times in seconds for BoCon versus Leader-Follower are 12 versus 9, 8 versus 8, 30 versus 22, 15 versus 10, and 18 versus 10. Overall means are 16.6 and 11.8.}]{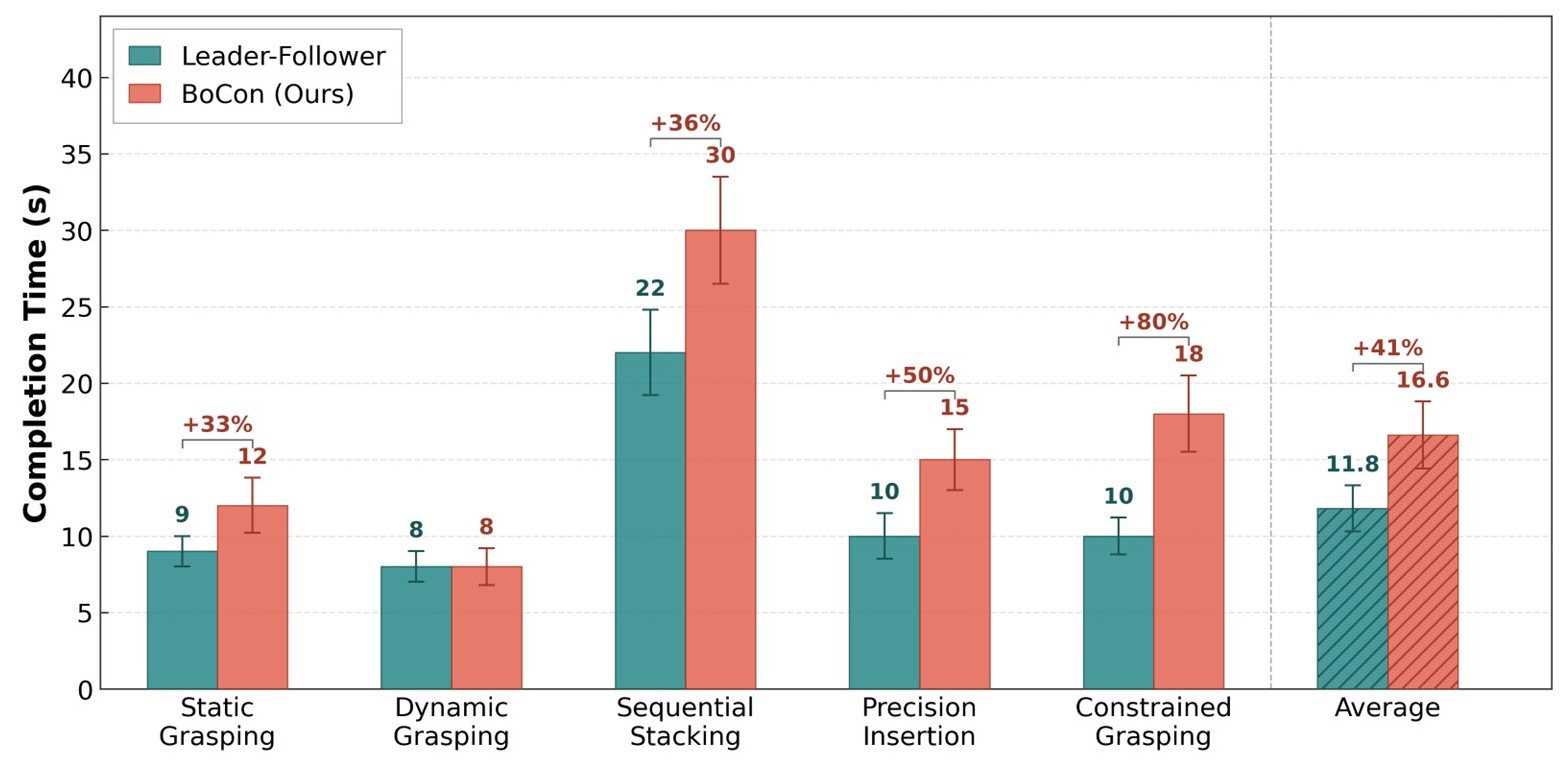}
    \caption{Comparison of completion time between BoCon and Leader-Follower across five manipulation tasks. The percentage annotations above each pair indicate the relative time difference of BoCon with respect to Leader-Follower. The hatched bars on the right represent the average completion time across all tasks. Error bars denote one standard deviation over repeated trials.}
    \label{fig:8}
\end{figure*}

Specifically, the BoCon achieves a success rate comparable to the leader-follower arm in simple tasks ($e.g.$, Task 1) and even slightly outperforms it in dynamic tasks ($e.g.$, Task 2), benefiting from BoCon's 60 Hz control frequency that provides sufficient responsiveness for tracking moving targets. For more demanding tasks requiring fine manipulation ($e.g.$, Task 4), the success rate gap widens to 7\%, primarily due to joystick resolution limitations and attitude sensor precision constraints, though the 90\% success rate still demonstrates BoCon's practical viability. In terms of motion quality, complementary and low-pass filters ensure sufficiently smooth trajectories, albeit with minor oscillations during rapid or large-range movements. The primary trade-off lies in positioning accuracy: the BoCon requires additional operation time to achieve equivalent precision, as it relies on indirect kinematic computation rather than the direct mechanical mapping inherent to the leader-follower architecture.

Fig. \ref{fig:8} summarizes the completion times for both devices when successfully completing all five tasks. On average, BoCon completes tasks in 16.6 s compared to 11.8 s for the leader-follower arm. Notably, this moderate time overhead is offset by BoCon's substantially lower hardware cost, compact form factor, and the elimination of a co-located master arm, making it a more practical solution for scalable data collection in diverse environments.

\subsection{Dataset Quality and Model Inference Performance }

To quantify the impact of the AASA paradigm on dataset quality, we build task-specific datasets from the successful trials of both the AASA-guided group and the unconstrained control group (No distinction between BoCon and Leader-Follower), then train a ACT imitation learning model on each dataset. Considering the inherent precision limits of the SO101 manipulator, we select three grasping-related tasks with relatively low inference difficulty (Tasks 1, 3, and 5) for model evaluation. The inference success rates of the ACT model trained on AASA-collected data are consistently and significantly higher than those of the model trained on unconstrained data across all selected tasks, as shown in Table \ref{tab:aasa}. 

\begin{table}
\caption{Comparison of the Inference Success Rate of Models Trained With and Without AASA Methodology}
\label{tab:aasa}
\begin{center}
\begin{tabular}{cccc}
\toprule
 & Task 1 & Task 3 & Task 5 \\
\midrule
AASA & 0.70 & 0.20 & 0.54 \\
NONE & 0.45 & 0.07 & 0.28 \\
\bottomrule
\end{tabular}
\end{center}
\end{table}

The FITTS model \cite{gori2020feedback} reframes aimed movement as information transmission over a noisy channel: optimal performance requires the source (end-effector pose) to be matched to the channel's capacity. AASA's “angle-first, speed-second” logic achieves this source-channel matching, making the resulting motion sequences inherently more learnable for downstream models. This explains why policies trained on AASA-collected data achieve significantly higher inference success rates. These results conclusively demonstrate that the AASA data collection philosophy embeds structured motion priors into the demonstration data, enabling the model to learn more effective and generalizable manipulation strategies, thereby achieving a higher inference success rate in real-world task execution.

\subsection{Cost-benefit Analysis}

BoCon's most significant advantage lies in its extremely low cost. A complete BoCon system costs only \$20, while a leader-follower arm system with equivalent functionality requires duplicating a complete SO101 manipulator as the leader arm, costing approximately \$220, nearly ten times higher. For research teams needing to collect large-scale datasets, BoCon's cost advantage becomes even more pronounced. Beyond initial procurement costs, maintenance costs are also an important consideration for leader-follower arm solutions. Leader-follower arm systems contain multiple precision motors and sensors requiring regular calibration and maintenance. In contrast, BoCon's maintenance costs are almost negligible.

\subsection{Simulation Environment Adaptation}

\begin{figure}[htbp]
    \centering
    \includegraphics[width=1\linewidth,alt={Three image sequences show robot arms interacting with objects in RLBench, Robosuite, and MuJoCo.}]{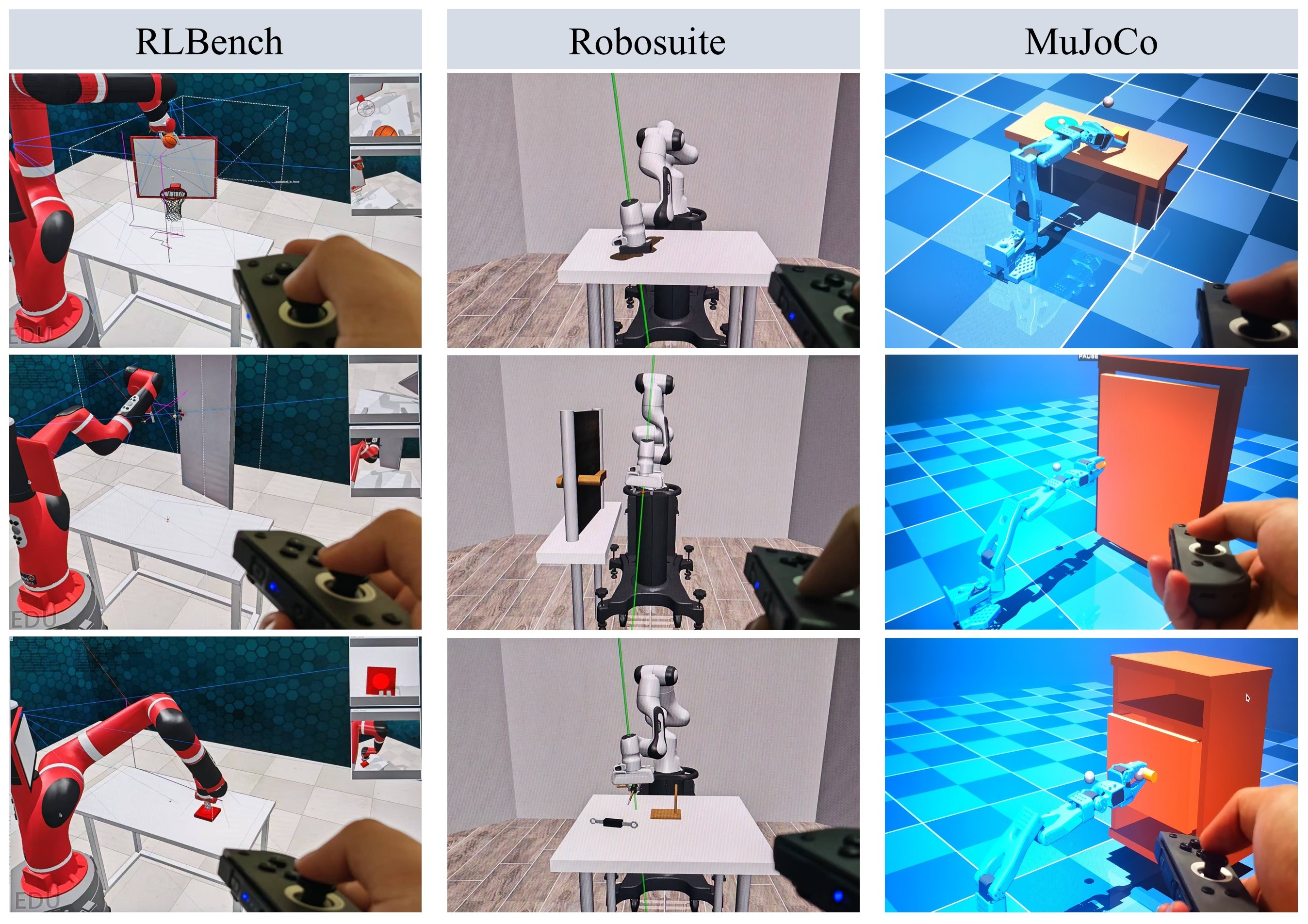}
    \caption{Various teleoperation demonstrations tasks in RLBench, Robosuite, and MuJoCo.}
    \label{fig:9}
\end{figure}

Furthermore, to expand the use cases of BoCon, we also test two other simulation benchmark environments: RLBench \cite{James2019RLBenchTR} and Robosuite \cite{Zhu2020robosuiteAM}. We teleoperate multiple mainstream manipulators including Sawyer and Panda, as shown in Fig. \ref{fig:9}. This opens up dual acquisition channels for simulation and real-world data, allowing users to collect simulation datasets for model training, which gives BoCon another advantage.

\section{Discussions and Conclusions}

Due to the controller's zero-drift error accumulation, occasional resetting to zero is required during each data collection session to reset error accumulation. This limits BoCon's capability in executing super long-duration. This is an inherent hardware limitation.

Currently, we have productized BoCon and are sharing it with the EI community, laboratories and individual researchers worldwide. We have also used it as a teaching tool for educational data collection in multiple universities. User feedback has been quite positive, with BoCon considered a low-cost and universal robot teleoperation solution.    

This paper introduces BoCon, a universal and highly extensible framework that offers an extremely cost-effective teleoperation solution through controller leading control. By comparing the BoCon and leader-follower teleoperation solutions for the SO101, its effectiveness is fully validated. Our BoCon framework can be adapted to most publicly available manipulators, reduce the cost and difficulty of collecting large-scale, high-quality demonstration data, and contribute to accelerating the development of embodied intelligence.

\section*{Acknowledgment}
The authors would like to thank Box2AI for the technical support and assistance provided throughout this work.

\bibliographystyle{IEEEtran}
\bibliography{BoCon}

\end{document}

%% file: authors.tex
\iflatexml
  \usepackage{authblk}
  \author[1]{Meilin Suo\textsuperscript{*}}
  \author[1]{Huanxu Lin\textsuperscript{*}}
  \author[1]{Jun Xie\textsuperscript{*}}
  \author[2,3]{Xiaoguang Ma\textsuperscript{\ensuremath{\dagger}}}
  \author[4]{Fuhai Chen}
  \affil[1]{Faculty of Robot Science and Engineering, Northeastern University, Shenyang 110819, China}
  \affil[2]{College of Information Science and Engineering, Northeastern University, China}
  \affil[3]{Foshan Graduate School, Northeastern University, Foshan 528311, China}
  \affil[4]{School of Computer and Data Science, Fuzhou University, Fuzhou 350108, China}
\else
  \newcommand{\equalcontributionmark}{\texorpdfstring{\textsuperscript{*}}{}}
  \author{Meilin Suo\equalcontributionmark, Huanxu Lin\equalcontributionmark,
    Jun Xie\equalcontributionmark, Xiaoguang Ma, and Fuhai Chen
    \thanks{\equalcontributionmark~Meilin Suo, Huanxu Lin, and Jun Xie contributed equally.}
    \thanks{Meilin Suo, Huanxu Lin, and Jun Xie are with the Faculty of Robot Science and Engineering, Northeastern University, Shenyang 110819, China. (e-mails: \href{mailto:suomeilin@mails.neu.edu.cn}{suomeilin@mails.neu.edu.cn}; \href{mailto:2402181@stu.neu.edu.cn}{2402181@stu.neu.edu.cn}; \href{mailto:2402187@stu.neu.edu.cn}{2402187@stu.neu.edu.cn}).}
    \thanks{Xiaoguang Ma is with the College of Information Science and Engineering, and the Foshan Graduate School, Northeastern University, Foshan 528311, China. (e-mail: \href{mailto:maxg@mail.neu.edu.cn}{maxg@mail.neu.edu.cn}).}
    \thanks{Fuhai Chen is with the School of Computer and Data Science, Fuzhou University, Fuzhou 350108, China. (e-mail: \href{mailto:chenfuhai3c@163.com}{chenfuhai3c@163.com}).}
    \thanks{Corresponding author: Xiaoguang Ma.}
  }
\fi